%% file: main.tex
\documentclass{article}
\usepackage{natbib}
\usepackage[letterpaper,margin=1in]{geometry}
\usepackage[T1]{fontenc}
\usepackage[utf8]{inputenc}
\usepackage{microtype}
\usepackage{booktabs}
\usepackage{amsmath,amssymb}
\usepackage[ruled,vlined,linesnumbered]{algorithm2e}
\usepackage{graphicx}
\usepackage{float}
\usepackage{array,tabularx,multirow}
\usepackage{xcolor}
\usepackage{colortbl}
\usepackage{url}
\usepackage{placeins}
\usepackage{wrapfig}
\usepackage[colorlinks=true,linkcolor=blue!50!black,citecolor=blue!50!black,urlcolor=blue!50!black]{hyperref}

\newcommand{\code}[1]{\texttt{#1}}
\newcommand{\yes}{\checkmark}
\newcommand{\no}{--}
\newcolumntype{Y}{>{\raggedright\arraybackslash}X}
\newcolumntype{C}{>{\centering\arraybackslash}X}
\SetKwInput{KwInput}{Input}
\SetKwInput{KwOutput}{Output}
\DontPrintSemicolon
\SetAlgoNlRelativeSize{-1}

\newif\ifshowcomments
\showcommentstrue          

\definecolor{derekcomment}{HTML}{993C2B}

\title{Recursive Task Evolution: Learner-Guided Task Construction for Terminal Agents}

\author{
  Derek Li$^{1,*}$ \quad Shaopeng Guo$^{1,*}$ \quad Chen Zhong$^{2,*}$ \quad Zhenhang Weng$^{2}$ \quad Siyu Qi$^{2}$ \\
  Qianyi Sun$^{1}$ \quad Kaiyang Guo$^{2}$ \quad Longfei Li$^{2,\dagger}$ \quad Yingxue Zhang$^{1,\dagger}$ \quad Feng Wen$^{2}$ \\[6pt]
  $^{1}$Huawei Noah's Ark Lab \quad $^{2}$Department of Foundation Model, 2012 Labs
}
\date{}

\begin{document}
\raggedbottom
\maketitle
\begin{NoHyper}
{\renewcommand{\thefootnote}{}
\footnotetext{$^{*}$Equal contribution.}
\footnotetext{$^{\dagger}$Correspondence to: \texttt{lilongfei52@huawei.com}, \texttt{yingxue.zhang@huawei.com}.}}
\end{NoHyper}

\begin{abstract}
Environment scaling expands the set of executable tasks available for training terminal agents.
We introduce \emph{Recursive Task Evolution} (RTE), which uses a model's attempts on existing tasks to decide what to build next.
A terminal agent's attempts can reveal operations it misses and intermediate states where it could use more practice.
Recursive Task Evolution uses these signals to decide what new training tasks should require and where they should begin.
\emph{Skill grafting} adapts an existing task to require a skill the model struggles to apply, while \emph{state grafting} builds a new task from an intermediate state the model reached.
Tasks constructed in one round can seed the next.
An Environment Builder implements each change, and a separate Verifier Author writes tests from the public instructions and the resulting environment.
We perform two rounds of evolution and use in total 5.8k reviewed trajectories for supervised fine-tuning.
On Terminal-Bench 2.1, Qwen3.5-27B's pass@1 rises from 42.70\% to 62.64\% and its pass@4 from 61.80\% to 76.40\%.
\end{abstract}

\input{introduction}
\input{related_work}
\input{method}
\input{experiments}
\FloatBarrier
\input{discussion}
\input{conclusion}
\FloatBarrier

\section*{Acknowledgments}
We thank Hongjian Gu, Yu Luo, Quan He, Jingyu Du, and Devansh Artwani for helpful discussions.

\bibliographystyle{plainnat}
\bibliography{references}

\clearpage
\appendix
\input{appendix_cases}
\input{appendix_state2task}
\input{appendix_learning}
\input{appendix_config}
\input{appendix_skill_coverage}
\input{appendix_dataset_stats}
\input{appendix_construction_evidence}
\input{appendix_grafting_trajectories}
\input{appendix_skill_gaps}

\FloatBarrier

\end{document}

%% file: introduction.tex
\begin{figure}[H]
    \centering
    \includegraphics[width=\linewidth]{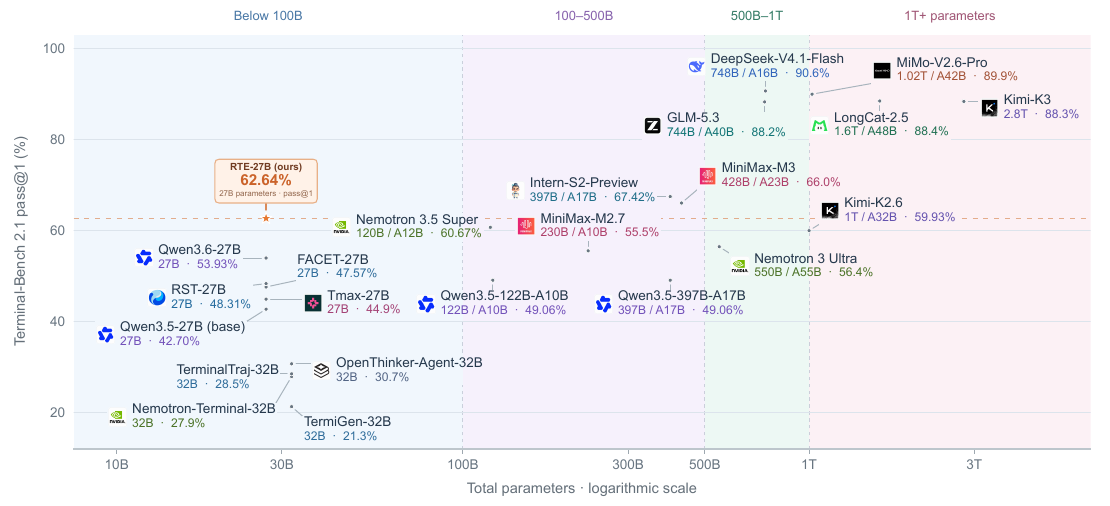}
    \caption{
        RTE-27B achieves 62.64\% pass@1 on Terminal-Bench 2.1, up from 42.70\% for its Qwen3.5-27B base model.
        Models are plotted by total parameter count on a logarithmic scale.
        Evaluation settings vary across sources.
    }
    \label{fig:tb21-model-comparison}
\end{figure}

\section{Introduction}
\label{sec:intro}

Methods for environment scaling can extend a terminal task into a longer
workflow or build new tasks in a workspace recovered from an agent trajectory
\citep{rst2026,terminaluniverse2026}.
\begin{figure}[!t]
    \centering
    \includegraphics[width=\textwidth]{
        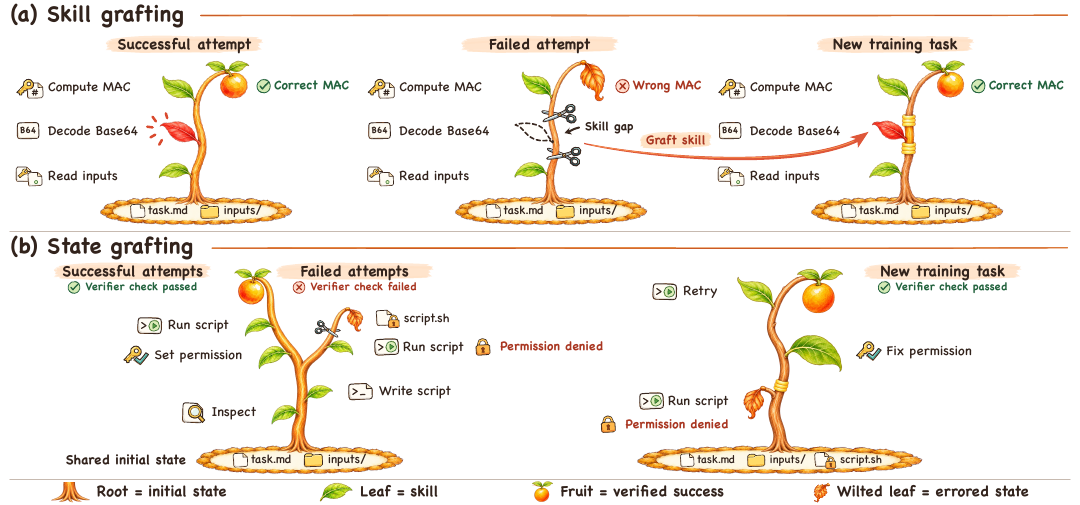
    }
    \caption{
        \textbf{Learner-guided task construction.}
        (a) Skill grafting turns a learner's skill gap into a
        requirement of a new task, illustrated by Base64
        decoding before MAC computation.
        (b) State grafting starts a new task from a selected state in
        a learner's trajectory. Here, the new task begins just after
        the learner tries to run \texttt{script.sh} and gets a
        \texttt{Permission denied} error. RTE restores the environment
        at that point and gives the agent a summary of the interaction
        so far. The continuation fixes the script's permissions and
        reruns it successfully.
        Soil represents each task's starting environment, roots reprebranches show
        task workflows, leaves represent skills, and fruit marks
        verified task completion.
    }
    \label{fig:grafting-motivation}
\end{figure}
Which tasks provide useful practice depends
in part on the agent being trained. For example, fine-tuning on the same TMax
demonstrations raised Qwen3-8B's mean score on Terminal-Bench Lite and lowered
Qwen3.5-9B's \citep{tmax2026}.
Terminal-Lego likewise finds that the better training set for
Qwen3-8B is not necessarily the better one for Qwen3-32B
\citep{terminallego2026}.
These findings motivate choosing tasks for the current
\emph{learner}, the model being trained.
\enlargethispage{\baselineskip}
Useful practice may also change as the learner improves.
Adaptive curricula use the learner's performance to select which tasks
to revisit \citep{jiang2021plr} or which environments to edit next
\citep{parkerholder2022accel}.

We introduce \emph{Recursive Task Evolution} (RTE), which uses
learner attempts to guide successive rounds of task construction.
Through \emph{skill grafting}, RTE turns identified skill gaps into
requirements for new tasks.
In addition, successful demonstrations of these tasks may omit the
situations created by the learner's own mistakes.
The learner may therefore lack examples of how to continue or recover
from the states it actually reaches.
\emph{State grafting} creates this practice by using intermediate
states from learner attempts as the starting points of new tasks.
A fixed \emph{solver} produces demonstrations on the constructed tasks.
At the end of each generation, we fine-tune the learner on all
demonstrations accepted so far, using the same training recipe each time.
The updated learner's attempts guide task construction in the next
generation (Figure~\ref{fig:overview}).

\input{overview_figure}

To guide skill grafting, a Reviewer first uses pass rate
to select seed tasks that the learner does not yet solve reliably.
It then examines these attempts for recurring errors and records
skills to practice in a shared library.
The library allows a difficulty found in one task to guide the
construction of another.
For example, a learner may repeatedly use a Base64-encoded key
without decoding it when computing a message authentication code.
The Reviewer selects Base64 decoding for practice.
RTE then adds encoded input to another task, making decoding
necessary to complete it.

To construct a state-grafted task, RTE replays a learner attempt
up to a decision point flagged by the Reviewer.
The solver inherits the environment and visible history at that
point, and its continuation demonstrates how to complete or repair
the work already begun.
For example, in the file-processing task shown in
Figure~\ref{fig:grafting-config-join}, the learner joined two
deduplicated temporary files and produced the correct output,
but left duplicates in both original files.
The solver resumed with the join already complete and repaired
the originals, demonstrating the missing steps from a state
the learner itself had reached.

Both grafting operators use the same multi-agent workflow
(\S\ref{sec:workflow}). A \textit{Task Architect} drafts the public
instruction for the new task and specifies how the environment should
change. An \textit{Environment Builder} inspects the parent task's
files and implements those changes. A separate \textit{Verifier Author}
inspects the resulting environment and writes tests for the outcomes
required by the public instruction. It has no access to the target
skill, the Architect's private rationale, or any solution. The Builder
and Verifier Author work as terminal agents, using terminal commands and
test results to decide what to inspect or revise next. A child task that
passes the construction checks can enter the next round as a candidate
parent. Running the same learner on the child can reveal a difficulty
that did not surface on the parent task (\S\ref{sec:loop}).

Our contributions are summarized below.
\begingroup
\settowidth{\leftmargini}{\labelitemi}
\addtolength{\leftmargini}{\labelsep}
\begin{itemize}
\setlength{\itemsep}{2pt}
\setlength{\parskip}{0pt}

\item \textbf{Learner-guided task evolution.}
We propose Recursive Task Evolution (RTE), which uses a learner's own
attempts to decide what its next training tasks should require and where
they should begin. \emph{Skill grafting} turns a skill missed on one
task into a requirement in another. \emph{State grafting} makes an
intermediate state reached by the learner the starting point for a new
task. Tasks constructed by either operator can seed the next round.

\item \textbf{Multi-agent task construction.}
We formulate task construction itself as a terminal task. An Environment
Builder uses terminal commands and test results to implement and revise a
proposed change. A separate Verifier Author derives its checks from the
public instruction and the resulting environment, without access to the
target skill or a reference solution. We demonstrate whether the instructions
require the intended operation, the environment supports it, and the
verifier checks its outcome (Appendix~\ref{app:construction-evidence}).

\enlargethispage{\baselineskip}
\item \textbf{Terminal-agent performance.}
After supervised fine-tuning on 5.8k reviewed trajectories
collected by RTE, Qwen3.5-27B reaches 62.64\% pass@1 and 76.40\% pass@4
on Terminal-Bench 2.1~\citep{terminalbench21} (Table~\ref{tab:main}).
In a separate task-level comparison, RTE-27B succeeds within four
attempts on 13 tasks for which all four base-model attempts failed
(\S\ref{sec:results}).

\end{itemize}
\endgroup

%% file: overview_figure.tex
\begin{figure}[t]
\centering
\includegraphics[width=\textwidth]{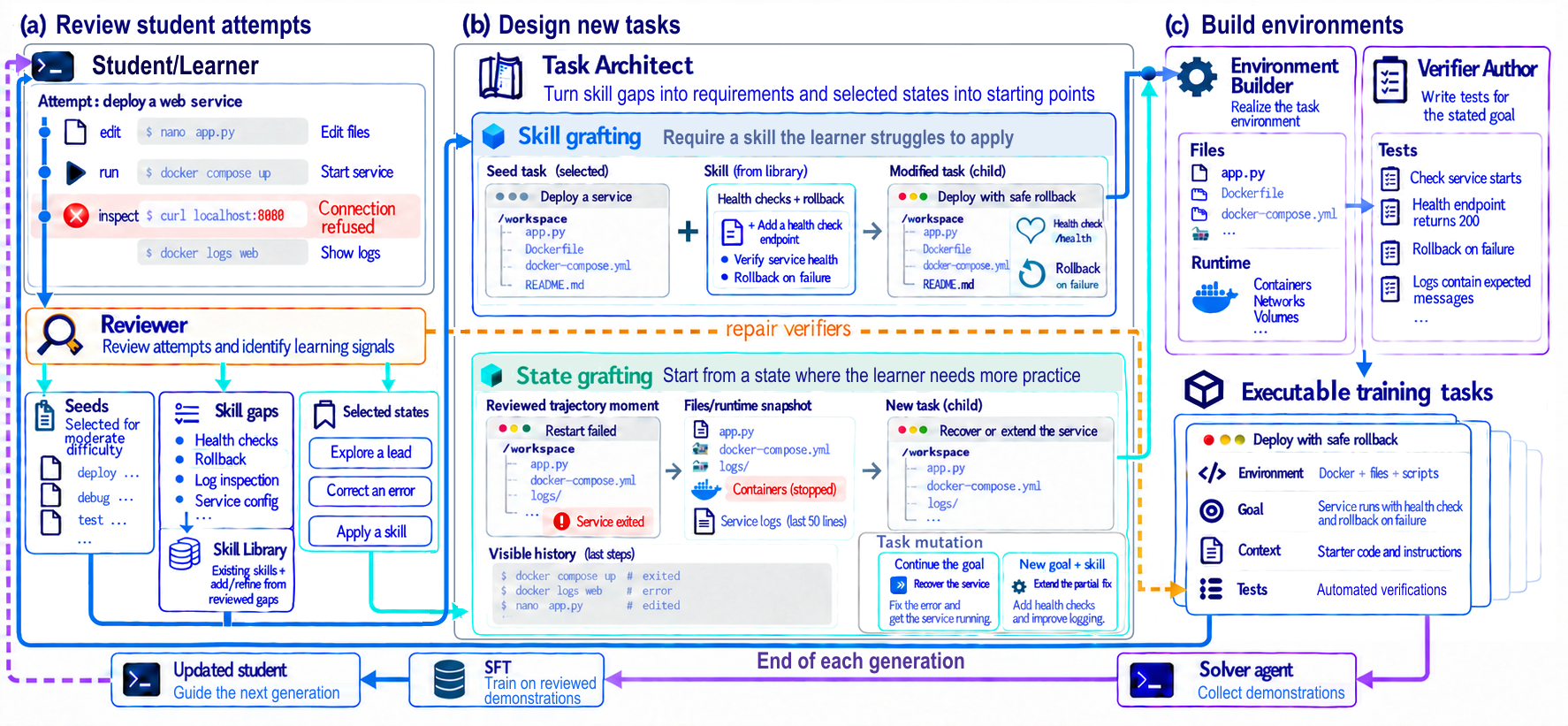}
\caption{\textbf{Recursive Task Evolution.}
(a) The Reviewer selects seeds using learner and solver runs, then examines learner attempts for skills to practice and states worth revisiting.
(b) In the web-service task example, the Task Architect can add health checks and rollback to the deployment task (skill grafting), or start a recovery task from the state where the service stopped (state grafting).
(c) The Environment Builder implements the change, and the Verifier Author writes tests from the public requirements and the resulting environment.
Accepted children can seed the next round. At the end of each generation, we fine-tune the next learner on the reviewed demonstrations collected so far.}
\label{fig:overview}
\end{figure}

%% file: related_work.tex
\section{Related Work}
\label{sec:related}

\input{positioning_table}

Nemotron-Terminal adapts existing problems into terminal tasks and also
generates tasks by combining predefined skills \citep{nemotronterminal2026}.
TMax builds on Nemotron-Terminal's domain and skill categories, varying user
roles and the complexity of the required workflows and commands to generate
new terminal tasks \citep{tmax2026}.
SkillSynth samples paths through a graph of command-line skills and turns
each sampled workflow into an executable task \citep{skillsynth2026}.
CLI-Universe samples tasks from a taxonomy of capabilities and grounds them
in real-world technical sources \citep{cliuniverse2026}.
RST recursively rewrites verified tasks. Rollout statistics can inform its
choice of parents, while the parent's files, tools, and dependencies guide
the choice of rewrite operator \citep{rst2026}.

Solver feedback can guide how difficult a new task should be and which
skills it should exercise. CalibForge uses
differences in which solvers succeed to calibrate candidate tasks
\citep{calibforge2026}, while Envs-FORGE uses each seed's pass rate to
choose how to transform it \citep{envsforge2026}.
AutoEnvScaling's proposer uses solver attempts to design an easier or harder
variant of a parent task and writes both the reference solution and the tests.
Fresh solver attempts then determine whether the new task falls within the
target difficulty range \citep{autoenvscaling2026}.
Skill Self-Play uses a skill library to guide task generation, favoring
skills that yield valid tasks of intermediate difficulty for its solver
\citep{skillselfplay2026}.
RTE uses its library to track operations the learner repeatedly misses or
misapplies. Through skill grafting, a step missed in one task can become a
requirement for completing another.

\enlargethispage{\baselineskip}
Terminal-Universe reconstructs workspaces from recorded agent interactions
and generates new tasks grounded in those workspaces \citep{terminaluniverse2026}.
TermiGen injects errors during trajectory collection so that its
demonstrations show how to correct them \citep{termigen2026}.
In RTE, the learner's own attempt determines where a new task can begin.
For example, if the learner reaches a useful intermediate state but
overlooks the next step, RTE can restore that state and its interaction
history so the next solver can practice the missed continuation.
Meta-Task lets an agent construct and validate new terminal tasks inside a
container \citep{metatask2026}. FACET separates test generation into its own
stage, but that stage receives the generated solution
\citep{facet2026}. Terminal-Universe uses a separate verifier author for
its single- and cross-workspace tasks \citep{terminaluniverse2026}.
In RTE, the verifier author sees the public instruction and the constructed
environment (Table~\ref{tab:positioning}). The target skill, the private design rationale, and reference
solutions are withheld, so the author must derive its checks from what
the task asks the solver to do.

%% file: positioning_table.tex
\begin{table}[!t]
\centering
\footnotesize
\setlength{\tabcolsep}{2.5pt}
\renewcommand{\arraystretch}{0.90}
\renewcommand{\no}{\ensuremath{\times}}
\begin{tabularx}{\textwidth}{@{}>{\raggedright\arraybackslash}p{2.6cm}*{6}{C}@{}}
\toprule
& \multicolumn{2}{c}{Task guidance} & \multicolumn{2}{c}{Task derivation} & \multicolumn{2}{c}{Task construction} \\
\cmidrule(lr){2-3}\cmidrule(lr){4-5}\cmidrule(l){6-7}
Method & Adaptive task difficulty & Learner-guided skill targeting & State reuse & Task evolution & Multi-agent task authoring & Independent verifier authoring \\
\midrule
TMax-15K\newline{\scriptsize\citep{tmax2026}} & \no & \no & \no & \no & \no & \no \\
FACET\newline{\scriptsize\citep{facet2026}} & \no & \no & \no & \no & \no & \no \\
Terminal-Universe\newline{\scriptsize\citep{terminaluniverse2026}} & \no & \no & \yes & \no & \yes & \yes \\
RST\newline{\scriptsize\citep{rst2026}} & \yes & \no & \no & \yes & \no & \no \\
CalibForge\newline{\scriptsize\citep{calibforge2026}} & \yes & \no & \no & \no & \no & \no \\
Envs-FORGE\newline{\scriptsize\citep{envsforge2026}} & \yes & \no & \no & \no & \no & \no \\
AutoEnvScaling\newline{\scriptsize\citep{autoenvscaling2026}} & \yes & \yes & \no & \yes & \no & \no \\
\midrule
\rowcolor{gray!12}
\textbf{RTE (ours)} & \yes & \yes & \yes & \yes & \yes & \yes \\
\bottomrule
\end{tabularx}
\caption{\textbf{How terminal-agent training tasks are constructed.}
Checkmarks indicate documented features. The two task-guidance columns indicate whether a method uses an agent's observed task performance to select or adjust tasks by difficulty and whether it uses learner errors to guide which skills to practice in new tasks.
State reuse starts a new task from an environment recovered from a prior interaction. Task evolution lets generated tasks become parents in later rounds.
The last two columns indicate whether tool-using agents build different task components and whether a separate test author writes checks without seeing a reference solution.}
\label{tab:positioning}
\end{table}

%% file: method.tex
\section{Recursive Task Evolution}
\label{sec:method}

RTE uses learner trajectories to select frontier seeds, update the skill library, and identify states for further practice. Skill grafting and state grafting construct new tasks from these sources. Within each generation, tasks evolve over successive rounds while the learner stays fixed. At the end of each generation, we train the next learner on the reviewed demonstrations collected so far. We first define tasks, learners, and mutations (\S\ref{sec:formulation}), then describe the learner signals (\S\ref{sec:signals}), construction workflow (\S\ref{sec:workflow}), two operators (\S\ref{sec:skillgraft}, \S\ref{sec:state2task}), and recursive loop (\S\ref{sec:loop}).

\subsection{Tasks, Learners, and Mutations}
\label{sec:formulation}

A terminal task $T=(E_0,g,c_0,V)$ specifies an initial environment $E_0$, a public goal $g$, the solver's starting context $c_0$, and an executable verifier $V$. For a task resumed mid-trajectory, $c_0$ includes the history visible to the solver at that point. The verifier normally checks the final state and can also inspect earlier events when the public goal requires it (Appendix~\ref{app:state2task}).

In generation $r$, the learner is $\pi_{r-1}$, with $\pi_0$ denoting the base model. We use a fixed solver $\mu$ and the same SFT recipe across generations. The mutation \mbox{$T'=M(T;E_t,c_t,\omega)$} constructs a child task from the parent's environment and solver-visible context at step $t$. \emph{Skill grafting} starts at $t=0$ and introduces a target skill $\omega$. \emph{State grafting} starts at a selected step $t>0$ in a learner trajectory and can also introduce a skill. A child selected as a parent can undergo another mutation in the next round.
\begin{equation}
T^{(i)}
\;\xrightarrow{\;M(\,\cdot\,;E_t,c_t,\omega)\;}\;
T^{(i+1)}
\;\xrightarrow[\text{if selected}]{\;M\;}\;
T^{(i+2)} .
\label{eq:mutation}
\end{equation}
Within a generation, the learner stays fixed as $i$ indexes successive construction rounds and $t$ denotes a step in the current parent's trajectory. Children that pass the construction checks form the next round's candidate pool, from which the Reviewer selects the new parents.

\subsection{Learner Signals}
\label{sec:signals}

At the start of each round, the current learner and the fixed solver attempt tasks from that round's candidate pool. Within a generation, the child tasks that pass construction checks in one round form the candidate pool for the next. Pass rates or disagreement among solvers can guide task selection and revision \citep{calibforge2026,envsforge2026}, much as regret guides environment selection in curriculum learning \citep{dennis2020paired,jiang2021plr}. The Reviewer examines learner attempts to identify skills for practice and decision points from which new tasks can begin.

\paragraph{Selecting parent tasks.}
We estimate the learner's pass rate on each candidate task as the fraction of its attempts that pass the verifier.
The Reviewer selects the task as a parent if this rate is below 0.5 and the fixed solver passes at least once.
This rule adapts seed difficulty to the current learner by filtering out tasks it already solves reliably.
The number of attempts per task can be chosen to fit the rollout budget, and the selection threshold can be adjusted to the learner's performance.
Any evaluated task can contribute an SFT demonstration, whether or not it is selected as a parent.
We use a run from the fixed solver only if it passes the verifier and we confirm that the execution was valid and the solution met the task's public requirements. 

\paragraph{Skill gaps update the library.}
The Reviewer examines learner attempts to identify operations the learner repeatedly misses or misapplies, such as skipping a recovery step or omitting a necessary check. It can diagnose these gaps directly from the learner's actions and their outcomes, or consult a reference solution to understand a failed attempt. Recurring gaps guide additions and revisions to the shared skill library. A skill identified on one task can then be selected for practice on another.

\paragraph{Reviewed states mark where to start.}
The Reviewer also flags decision points within learner trajectories on the selected seeds for one of three reasons: the learner found a promising lead but did not pursue it, left an error that must be corrected, or reached a state where a useful skill applies. Flags come from successful trajectories as well as failed ones, since a successful run can still contain a costly mistake or an unexplored alternative. These flagged states are the sources for state grafting (\S\ref{sec:state2task}).

\subsection{Construction Workflow}
\label{sec:workflow}

We formulate task construction itself as a terminal task. For either graft, the Task Architect specifies the child's public instruction, the authorized environment changes, and the required checks. The Environment Builder implements the changes, and a separate Verifier Author writes the tests. Both work as OpenCode agents\footnote{\url{https://opencode.ai}} in a sandbox. Each decides what to inspect and how to proceed from command outputs and check results, with write access limited to its own output directory (Appendix~\ref{app:trace}).

The Builder receives the objective, authorized changes, runtime details, and
target skill when one is specified. RTE generates no reference solution for
the child. The Verifier Author writes its tests using only the public
instruction, the resulting environment, and the parent task's checks
(Table~\ref{tab:roles}). We withhold the target skill from the Verifier Author so that
it judges solutions against the public task requirements. In the maze task
(Appendix~\ref{app:cases}), the target skill was probability, but the task
asked the solver to write tests for the game. A test
suite passed on the original game and detected all five faulty variants,
earning credit for exactly what the task asked it to do. Its success without
a probability calculation also showed the Reviewer what needed to change:
to give the learner practice in probability, the task would have to require
an outcome that depended on it.

Before solver attempts, the host checks that the environment builds, the
declared initial conditions hold, and the verifier rejects an unmodified
submission. It also checks that the agents left their inputs intact and that
the Builder made only authorized changes. After solver attempts, the Reviewer
can return the task or verifier for repair. With both pipelines using GLM-5.2
and the same execution harness, RTE passed the construction checks on 174 of
the 255 requested variants from the 85 seeds for which we found no working build
in our Nemotron-Terminal reproduction (Appendix~\ref{app:construction-evidence}).
Only passing children can seed the next round. Giving the construction agents
a chance to inspect and repair failures helps keep harder-to-build seeds
represented in later rounds, reducing the risk that the task pool favors
tasks simply because their environments are easy to build.

\subsection{Skill Grafting: Bringing Needed Capabilities into Verified Tasks}
\label{sec:skillgraft}

The Reviewer uses recurring learner errors to update the skill library (\S\ref{sec:signals}). A skill missed on one task can therefore be practiced on another whose workflow calls for it. For each seed task and mutation type, RTE combines BM25 lexical matches with additional skills suggested by an LLM from the same library. An LLM reranker selects a skill and identifies the step in the modified task that should require it.

The Architect changes an input, intermediate step, or deliverable using one of six mutation types (Appendix~\ref{app:cases}, Table~\ref{tab:operators}). For example, a seed asks for a script that computes message authentication codes (MACs). To introduce Base64 decoding, the Builder adds a second key and message in encoded form. The public instruction requires the script to repeat the calculation with these inputs. The verifier decodes them independently and recomputes the expected MAC. Using the encoded strings directly gives the wrong digest. If a script can ignore the encoded inputs and still satisfy the public instruction, the Reviewer rejects the graft.

\subsection{State Grafting: Starting New Tasks from Learner States}
\label{sec:state2task}

Long-horizon tasks give a learner little practice at late decisions. Reaching a later decision may require a long prefix, which an early mistake can cut short. After a mistake, a learner may reach a state that does not appear in the demonstrations. Even a completed trajectory shows only one continuation from each visited state. As in DAgger \citep{ross2011dagger}, the learner's own behavior determines which states are available for expert supervision. RTE replays the trajectory to restore a selected state and constructs a new task from it, following Go-Explore's strategy of returning to a state before exploring from it \citep{ecoffet2021goexplore}.

\paragraph{State replay.}
At a flagged step $t$, the starting point for the child task comprises the environment $E_t$ (files, dependencies, and runtime conditions) and the history $c_t$ visible to the learner. The goal is to restore the runtime conditions that determine what the solver will observe when it resumes, including any services the task depends on \citep{statefork2026}. On a disposable copy of the restored environment, we rerun the parent's checks to identify outstanding requirements. To start a continuation, we replay the parent trajectory up to the selected decision point to restore the terminal environment. The harness then compacts the learner-visible history $c_t$ and supplies the child task's public instruction as the next prompt.

\paragraph{Task mutation.}
The grafted task takes one of three forms. A \emph{continuation} retains the parent goal $g$. The solver takes over the partial work and finishes the task. For requirements that depend on earlier events, the verifier evaluates the fixed trajectory prefix together with the new solver's actions (Appendix~\ref{app:state2task}). A \emph{recovery} task explicitly requires the solver to diagnose and repair a fault in the inherited state before completing the remaining work. A \emph{goal-extended} task uses a valuable intermediate state as the basis for new obligations, such as adding atomic deployment and rollback to a partly configured deployment, and may bind a skill that applies at that state. For all three task types, the task statement describes the goal and what the solver can observe at the starting point, such as file contents or command output. For example, the Reviewer may trace a \texttt{Permission denied} error to a missing execute bit on a script. The task statement shows the failed command and its output, leaving the solver to determine why execution failed.

\paragraph{Verification.}
The Verifier Author writes checks $V'$ for the child's public goal $g'$ using the restored environment and the parent's checks. The learner's actions after the selected step and the Reviewer's private rationale are withheld. The shared construction gates (\S\ref{sec:workflow}) require an unmodified submission from the grafted start to fail $V'$.

\subsection{Recursive Task Construction}
\label{sec:loop}

\input{algorithm}

Within a generation, the learner's weights stay fixed as tasks evolve, and
its attempts on a new task may reveal a difficulty that was not apparent
in the parent task. For example, in the parent task, the learner created a
Django project and app with the correct names but placed them in the wrong
directory. The child task asked the learner to write a reusable command
for creating the project in a specified directory. It also introduced a new
requirement: the command had to reject invalid arguments. In all four
attempts, the same learner passed the command-execution check but failed
the check for rejecting invalid arguments. Testing this new requirement
exposed a gap in argument validation that the parent attempt had not
revealed, giving the Reviewer a reason to consider it for further practice.

At the end of each generation, the fixed SFT recipe trains the next learner on all accepted demonstrations (Appendix~\ref{app:learning}). The updated learner is evaluated on a candidate pool that can include earlier parents and children as well as new external tasks. Its performance and trajectories guide the next generation's choice of parents, target skills, and starting states.

%% file: algorithm.tex
\begin{algorithm}[t]
\small
\KwInput{initial candidate pool $\mathcal{C}_0$, skill library $\mathcal{K}$, learner $\pi_0$, fixed solver $\mu$, training procedure $\mathcal{L}$, rounds per generation $K$}
Let $\mathcal{R}(T)$ be the set of trajectories from $\mu$ on task $T$ that meet the training criteria in \S\ref{sec:signals}.\;
$\mathcal{D}\leftarrow\varnothing$\;
\For{generation $r=1,2,\dots$}{
  $\mathcal{C}\leftarrow\mathcal{C}_0$ if $r=1$; otherwise a candidate pool drawn from available training tasks and any new external candidates\;
  \For{round $i=1,\dots,K$}{
    Run $\pi_{r-1}$ and $\mu$ on $\mathcal{C}$; $\mathcal{D}\leftarrow\mathcal{D}\cup\bigcup_{T\in\mathcal{C}}\mathcal{R}(T)$\;
    Reviewer selects parent seeds $\mathcal{B}$ from $\mathcal{C}$ using the criterion in \S\ref{sec:signals}, including in the first round\;
    Update $\mathcal{K}$ from skill gaps; flag states $\mathcal{Z}$ in learner trajectories on $\mathcal{B}$\;
    \textbf{In parallel:} $\textsc{GraftSkill}(T,\omega)$ for $T\in\mathcal{B}$ and a skill $\omega\in\mathcal{K}$ matched to $T$; $\textsc{GraftState}(T,E_t,c_t)$ for $(T,E_t,c_t)\in\mathcal{Z}$\;
    Build environments and verifiers; keep tasks that pass construction gates\;
    $\mathcal{C}\leftarrow$ only the children constructed in this round; retain $\mathcal{D}$\;
  }
  Run $\pi_{r-1}$ and $\mu$ on the final children $\mathcal{C}$; $\mathcal{D}\leftarrow\mathcal{D}\cup\bigcup_{T\in\mathcal{C}}\mathcal{R}(T)$\;
  $\pi_{r}\leftarrow\mathcal{L}(\mathcal{D})$\;
}
\caption{Recursive Task Evolution. Within a generation, the learner stays fixed while each round selects parents from the current candidate pool. Children that pass construction checks form the next round's candidate pool. At the end of each generation, we fine-tune the next learner on all demonstrations accumulated in $\mathcal{D}$.}
\label{alg:rte}
\end{algorithm}

%% file: experiments.tex
\section{Experiments}
\label{sec:experiments}

\input{data_construction}

\subsection{Experiment Setup}
\label{sec:setup}

We fine-tune Qwen3.5-27B on reviewed demonstrations from tasks constructed through skill or state grafting.
Appendix~\ref{app:config} lists the training hyperparameters.
We evaluate each model on all 89 tasks in Terminal-Bench~2.1 \citep{terminalbench21} using four paired seeds per task.
The task-level comparison in Section~\ref{sec:results} uses the Terminus-2 agent in the Harbor framework.
For the RTE runs, we sample at a temperature of 1.0 and a top-$p$ value of 0.9, with thinking and interleaved thinking enabled.
Each attempt is limited to 300 assistant turns and 6 hours of agent execution.
The context window is 262,144 tokens, and each actor response is capped at 16,384 tokens, including reasoning.
The agent automatically summarizes its history when the context exceeds 80\% of the window.
We report pass@1 averaged across the four seeds and compute pass@4 using the unbiased estimator of \citet{chen2021codex}.

%% file: data_construction.tex
\subsection{Data Construction}
\label{sec:data}

\paragraph{Seed tasks.}
The initial candidate pool provides executable contexts from which the Reviewer selects seeds using the current learner's rollouts and the pass@$k$ criterion in Appendix~\ref{app:learning} (Eq.~\ref{eq:frontier}). Candidates come from three sources. (i) We draw existing verified tasks from the TerminalWorld benchmark \citep{terminalworldbench2026} and Terminal-Lego \citep{terminallego2026}. (ii) We use procedural generation for task families in which inputs can vary while the rule for checking the result stays fixed. For example, in a multiprocess training task, we generate numerical inputs and independently compute the expected forward outputs and gradients for each input. (iii) For skill-based synthesis, we adapt Nemotron-Terminal's approach \citep{nemotronterminal2026} to generate seed candidates from domain-specific skill catalogs. Each task centers on one core operation and its supporting steps within a shared prebuilt environment. Candidates from all three sources are assembled outside the mutation loop and pass the same construction gates as constructed tasks (\S\ref{sec:workflow}). Learner rollouts on this pool supply the review evidence for selecting the first round's seeds. We built each generation of tasks in two rounds.
After the first generation, we fine-tuned the learner on the reviewed demonstrations collected so far.
We then used the updated learner's rollouts to decide which tasks to construct in the second generation
(Table~\ref{tab:generation-results}).


\paragraph{Skill library.}
We initialize the skill library from curated public agent-skill documentation, linking each skill to passage-level cards that describe the operation and when it applies. The Reviewer examines the learner's attempts on candidate tasks to identify operations it repeatedly misses or misapplies.
These observations guide additions and revisions to the skill library (\S\ref{sec:signals}).
For skill grafting, RTE selects a skill that fits the seed's workflow. The library used in our task synthesis contains 517 skills and 1{,}697 passage cards.


%% file: discussion.tex
\input{main_results_table}

\section{Discussion}
\label{sec:analysis}

We report the main benchmark results (\S\ref{sec:results}), then examine changes in task performance after SFT (\S\ref{sec:sft-transfer}) and skill coverage in the training tasks (\S\ref{sec:skill-coverage}).

\subsection{Main Results}
\label{sec:results}

After supervised fine-tuning on 5.8k reviewed trajectories, RTE-27B reaches 62.64\% pass@1 and 76.40\% pass@4 on Terminal-Bench 2.1, compared with 42.70\% and 61.80\% for its Qwen3.5-27B base model (Table~\ref{tab:main}).
In a separate task-level comparison, RTE-27B solved 13 tasks within four attempts for which the base model recorded no successful attempt.
The CompCert traces illustrate a change in solver behavior.
All four RTE-27B runs tested whether the compiler they built could link a program, a check the base model performed in only one run (Figure~\ref{fig:grafting-compcert}, Appendix~\ref{app:grafting-trajectories}).

RST provides a baseline for recursive task generation without learner-guided skill targeting.
It uses the parent task's files, tools, and dependencies to choose how to extend the task.
\citet[Appendix~F]{rst2026} report using 10{,}778 trajectory examples in their combined-data SFT run.
With Qwen3.5-27B as the common base model, RST-27B reaches 48.31\% pass@1 and 59.55\% pass@4, and RTE-27B scores higher on both measures.
Across the 89 tasks, RTE-27B's estimated pass@4 was higher than the base model's on 23 tasks and lower on one.
For RST-27B, the corresponding counts were eight and seven.

\subsection{Identifying Skill Gaps from Learner Attempts}
\label{sec:sft-transfer}

RTE aims to generate tasks that address the current learner's
skill gaps. To understand how learner attempts can reveal these
gaps, we revisit Qwen3.5-9B fine-tuning experiments using
TMax~\citep{tmax2026}, SWE-Smith~\citep{swesmith2025},
Terminal-Lego~\citep{terminallego2026}, and RST~\citep{rst2026}.
TMax and SWE-Smith score lower overall than the base
(12.7\% versus 15.0\%; Figure~\ref{fig:sft-overall-and-skills}(a)),
yet each solves tasks that the base did not solve in any of its
three recorded attempts. 

We examine 19 model--task pairs spanning 13 distinct tasks.
In each case, the fine-tuned checkpoint solved the task at least once,
and the base model had no recorded success.
We compare the available trajectories to find required steps that
the base skips or performs incorrectly, but the fine-tuned model
completes correctly. These differences point to specific skill gaps
that may explain why the base fails and the fine-tuned model succeeds.
The right heatmap in Figure~\ref{fig:sft-overall-and-skills}(b) shows
related practice in the training sources: $\checkmark$ denotes many
tasks demonstrating the operation, $\circ$ a few, and -- no clear
match. For example, TMax, SWE-Smith, and RST contain date-formatting
demonstrations and improve on the certificate task, whereas
Terminal-Lego shows neither a clear match nor an improvement.
Across these selected cases, the results are consistent with
the hypothesis that practice of a shared skill supports transfer
between tasks with different goals.

\input{discussion_sft_figure}

In eight of the 19 selected model--task comparisons, we could identify
the step the base model got wrong and find that same operation in both
the skill library and a source demonstration.
On \texttt{openssl-\allowbreak{}selfsigned-\allowbreak{}cert}, all three base-model attempts
created a valid certificate and passed five of six checks.
Each failed the date-format check because it
printed the expiration date in OpenSSL's native format. A passing TMax
attempt used Python's \texttt{strftime} with the format string
\texttt{\%Y-\%m-\%d} to produce the required \texttt{YYYY-MM-DD} date. Tracing the failure to that conversion revealed
why a log-processing task offered relevant practice. A TMax demonstration
used the same format string when exporting dates from translation logs
to CSV (Appendix Figure~\ref{fig:app-sft-date-format}).
On \texttt{pytorch-model-recovery}, one base attempt saves
\texttt{pos\_encoder} instead of \texttt{pos\_encoder.pe},
while a passing TMax attempt preserves the nested key.
A related TMax source example reconstructs a matching model
before loading its saved weights. Appendix
Figure~\ref{fig:app-sft-checkpoint-keys} shows this connection,
including the exact library entry and native verifier results.

\subsection{Skill coverage at a fixed task budget}
\label{sec:skill-coverage}

We randomly sampled about 200 tasks from each available dataset generated by methods under comparison, the samples covered 147 distinct skills on average for RTE,
compared with 84 for TMax, 76 for RST, and 47 for FACET
(Figure~\ref{fig:skill-coverage}a). The full set of 790 assessed RTE tasks
covers 273 skills. To illustrate how we count skill coverage, consider three variants of a task
that asks the learner to join three text files in order (Appendix~\ref{app:cases}).
In the variant intended to exercise text editing, the generator changes the
contents of the first file before the learner receives it. The original script
still joins the three files correctly, so the learner can complete this variant
without editing any text. The second targets file discovery, yet
the learner can produce the required byte count by naming the three input
files directly. The third makes compression necessary by requiring both the
joined file and a compressed copy that the verifier decompresses and checks
against the original. We count a skill as covered if solving at least one sampled task as instructed requires the corresponding operation.

\input{discussion_skill_figure}

For Figure~\ref{fig:skill-coverage}b, we randomly sampled 200 tasks from each method's training set. For each skill, we counted how many tasks in each reference sample (RST, TMax, and FACET) were confirmed to require it. We classified the skill as rare if all three counts were two or less. The RTE sample covers 150 distinct skills meeting this criterion, compared with 25 for RST, 26 for TMax, and 14 for FACET. The same RTE sample also spans 24 primary domains, compared with 18, 19, and 8 in the reference samples (Appendix~\ref{app:skill-domains}).

%% file: main_results_table.tex
\begin{table}[!t]
\centering
\footnotesize
\setlength{\tabcolsep}{3pt}
\begin{tabular*}{\textwidth}{@{\extracolsep{\fill}}>{\raggedright\arraybackslash}p{3.3cm}lclcc@{}}
\toprule
Model & Base model & Data size & Scaffold & \multicolumn{2}{c}{Terminal-Bench 2.1} \\
\cmidrule(l){5-6}
& & & & pass@1 & pass@4 \\
\midrule
\multicolumn{6}{@{}l}{\textit{Base model}} \\
Qwen3.5-27B & -- & -- & Terminus-2 & $42.70^{\dagger}$ & $61.80^{\dagger}$ \\
\midrule
\multicolumn{6}{@{}l}{\textit{Terminal task synthesis methods}} \\
TerminalTraj-32B\newline{\scriptsize\citep{terminaltraj2026}} & Qwen2.5-Coder-32B & 50.7k & Terminus-2 & $28.5^{*}$ & -- \\
TermiGen-32B\newline{\scriptsize\citep{termigen2026}} & Qwen2.5-Coder-32B & 3.3k & BashAgent & $21.3^{*}$ & -- \\
Nemotron-Terminal-32B\newline{\scriptsize\citep{nemotronterminal2026}} & Qwen3-32B & 490k & Terminus-2 & $27.9^{*}$ & -- \\
OpenThinkerAgent-32B\newline{\scriptsize\citep{openthinkeragent32b2026}} & Qwen3-32B & 100k & Terminus-2 & $30.7^{*}$ & -- \\
Tmax-27B\newline{\scriptsize\citep{tmax2026}} & Qwen3.6-27B & 14.6k & Vanillux2Agent & 44.9 & -- \\
FACET-Terminal-27B\newline{\scriptsize\citep{facet2026}} & Qwen3.5-27B & 1.2k & Terminus-2 & 47.6 & -- \\
RST-27B\newline{\scriptsize\citep{rst2026}} & Qwen3.5-27B & 10.8k SFT examples & Terminus-2 & $48.31^{\dagger}$ & $59.55^{\dagger}$ \\
\midrule
\textbf{RTE-27B (ours)} & Qwen3.5-27B & 5.8k & Terminus-2 & $\mathbf{62.64}$ & $\mathbf{76.40}$ \\
\bottomrule
\end{tabular*}
\caption{Terminal-Bench 2.1 results (\%). Baseline scores come from our evaluations ($^{\dagger}$), \citet[Table~3]{terminaluniverse2026} ($^{*}$), or the cited model reports. Data size counts training trajectories for RTE. The RST entry refers to the combined-data SFT run reported by \citet[Appendix~F]{rst2026}. Other entries use the units reported by their sources. Appendix~\ref{app:config} describes the runs used for the task-level comparison in \S\ref{sec:results}.}
\label{tab:main}
\end{table}

%% file: discussion_sft_figure.tex
\begin{figure}[H]
\centering
\includegraphics[width=\textwidth]{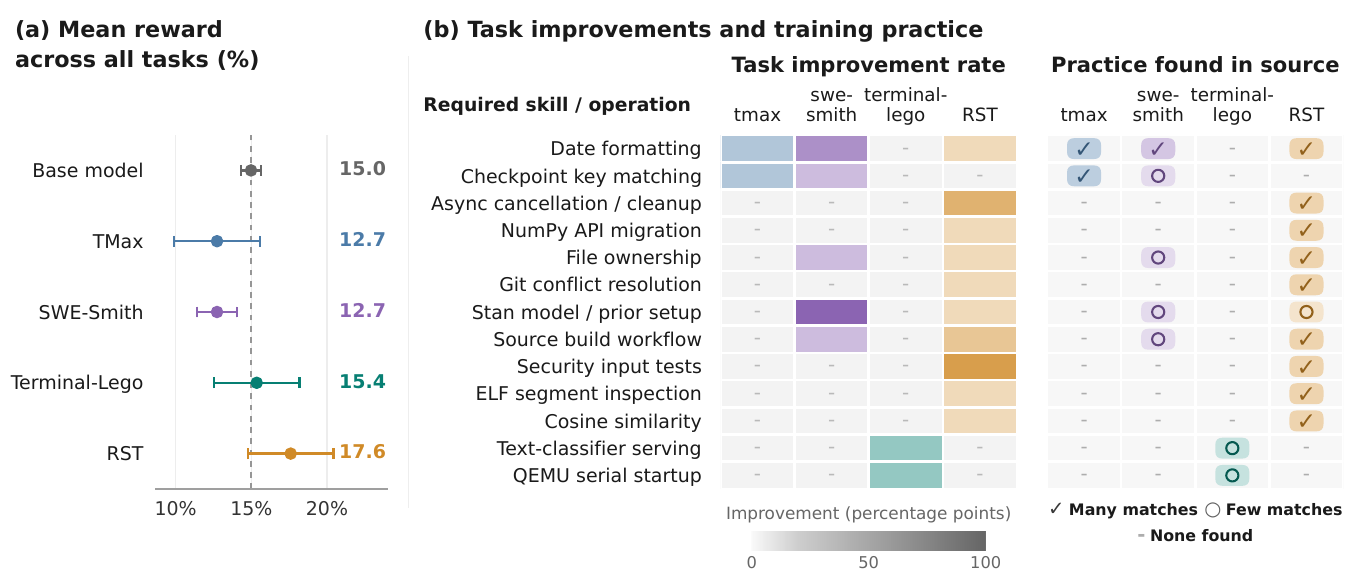}
\caption{\textbf{Overall task outcomes and related training practice.}
(a) Mean reward across all tasks; whiskers show one sample standard
deviation across recorded runs. We used inference settings chosen to suit each model variant.
RST was evaluated with thinking off and the base model (15.0\%) with thinking on.
The Terminal-Lego and RST checkpoints also differ from those in panel (b).
(b) Each row names a skill associated with one selected benchmark task.
The left heatmap shows the change in success rate on that task, in
percentage points; the right shows related practice for the same skill
in the training sources. }
\label{fig:sft-overall-and-skills}
\end{figure}

%% file: discussion_skill_figure.tex
\begin{figure}[!t]
\centering
\includegraphics[width=0.95\textwidth]{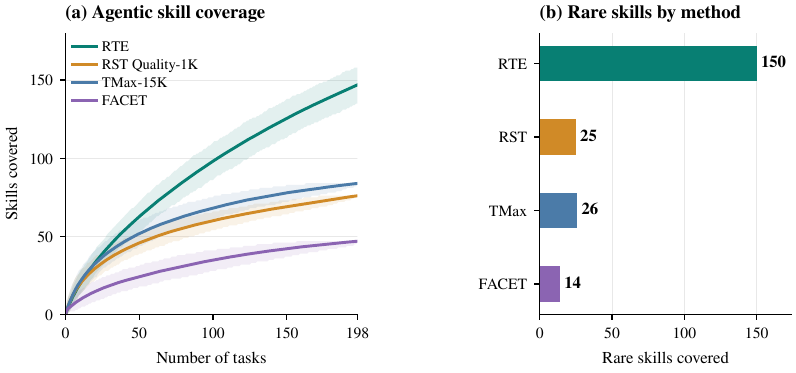}
\caption{\textbf{Skill coverage at a fixed task count.}
\textbf{(a)} At about 200 randomly sampled tasks per method, average coverage is 147 distinct skills for RTE, 84 for TMax, 76 for RST, and 47 for FACET.
A skill counts as covered once a task requires it. We shuffle the tasks 1{,}000 times and count the skills covered as each task is added. At each sample size, the line shows the average count and the shaded band spans the middle 95\% of counts.
\textbf{(b)} Each bar shows the number of distinct rare skills covered by 200 randomly sampled tasks from that method's training set. A skill is rare here if at most two tasks in each of the RST, TMax, and FACET samples require it.}
\label{fig:skill-coverage}
\end{figure}

%% file: conclusion.tex
\section{Conclusion}
\label{sec:conclusion}

We studied task evolution as a design dimension of environment scaling for terminal agents. Recursive Task Evolution uses a learner's own attempts to decide what its next training tasks should require and where they should begin. In particular, skill grafting makes an operation the learner missed on one task a requirement in another. State grafting starts a new task from a decision point the learner reached. The Builder implements each change, and a separate Verifier Author writes tests from the public instruction and the resulting environment. After fine-tuning on 5.8k reviewed trajectories, Qwen3.5-27B reached 62.64\% pass@1 and 76.40\% pass@4 on Terminal-Bench 2.1. Treating task construction as part of the learning loop, rather than as a preprocessing step, RTE points toward a form of recursive self-improvement in which each generation of a terminal agent learns to diagnose its own skill gaps and turn that diagnosis into training tasks for the next generation.

\section*{Limitations}

We chose the initial seed pool from a limited selection of terminal tasks (\S\ref{sec:data}). These tasks shape which errors the Reviewer can observe in the first construction round. How strongly the choice of seeds continues to influence the skills practiced in later generations remains an open question.

%% file: appendix_cases.tex
\section{Examples of Task Construction}
\label{app:cases}

\input{operator_table}

\paragraph{One seed, three children.}
Table~\ref{tab:case-00186} shows three variants of a parent task that asks the solver to concatenate \code{1.txt}, \code{2.txt}, and \code{3.txt} in order into \code{0.txt}.

\begin{table}[h]
\centering
\small
\begin{tabularx}{\textwidth}{@{}>{\raggedright\arraybackslash}p{2.65cm}YY@{}}
\toprule
Mutation (target operation) & What the child asks & Does the child require the target operation? \\
\midrule
Fixture variation (text editing) & Join the same three files after the contents of \code{1.txt} have changed. & No. The input file has already been edited, so the parent script still works. \\
\addlinespace
Workflow deepening (file discovery) & Also list the \code{.txt} inputs and report the byte count of \code{0.txt}, ignoring an added \code{.md} file. & No. The solver can name the three input files directly. \\
\addlinespace
Additional constraint (compression) & Produce both \code{0.txt} and a compressed copy, \code{0.txt.gz}. & Yes. The verifier decompresses the submitted copy and checks it against the joined file. \\
\bottomrule
\end{tabularx}
\caption{Children of \code{lego\_\_task\_00186}.}
\label{tab:case-00186}
\end{table}

\paragraph{Role conversion.}
The parent task \code{tw\_753473} asks the solver to play a maze game, and the child asks it to write tests for the same game. To earn credit, the tests must pass on the original game and detect at least four of five faulty variants. In a manual check, a test suite detected all five and earned credit without using probability, the skill selected for the child.

\paragraph{A construction trace.}
\label{app:trace}
In a task that added branch coverage to an MQTT smoke test, the Environment Builder inspected the parent build files and added a C fixture with a conditional branch. The Verifier Author read the resulting files and the parent tests, then revised the check to require \code{gcov} evidence that the branch had been taken. The check tested only the format of the reported percentage. Whether the fixture reached the running container remains unverified.

%% file: operator_table.tex
\begin{table}[!htb]
\centering
\small
\begin{tabularx}{\textwidth}{@{}>{\raggedright\arraybackslash}p{3.5cm}Y@{}}
\toprule
Mutation type & Change to the parent task \\
\midrule
Parameter or fixture variation & Vary input values or fixtures while preserving the expected form and meaning of the result. \\
Erroneous initial state & Introduce a defect the solver must diagnose and repair to meet the original goal. \\
Workflow deepening & Add a step that uses the output of an earlier step. \\
Additional constraint & Require a checkable property, such as preserving the original file when compressing it. \\
Interface recontextualization & Expose the same computation through a new interface, such as a command-line tool. \\
Role conversion & Change the solver's assignment, for example from operating a program to testing it. \\
\bottomrule
\end{tabularx}
\caption{Six mutation types used in skill grafting (\S\ref{sec:skillgraft}).}
\label{tab:operators}
\end{table}

%% file: appendix_state2task.tex
\section{Replay and Verification in State Grafting}
\label{app:state2task}

\paragraph{Restoring the starting state.}
Replay restores the workspace and the runtime conditions that affect what the solver can do or observe at step $t$. The harness compacts the history visible to the learner at $t$, giving the next solver a shorter account of what the learner had tried and observed by that point. Replay checks run on a disposable copy so that their side effects stay out of the starting workspace and their diagnostic output stays out of this account. If an essential file or service cannot be restored, the flagged state remains a candidate.

\paragraph{Verifying a continuation.}
When a public requirement depends on earlier events, the verdict is $V(\tau_{<t}\oplus\tau^{\mathrm{new}}_{\ge t})$, where the learner's prefix is fixed and the new solver supplies the suffix. Even when the solver's history is compacted, the verifier must retain the earlier artifact or event record needed to check that requirement. For example, if a file must remain unchanged throughout execution, restoring its contents at the end cannot undo an earlier edit. A state from which the original goal is already impossible is ineligible for continuation.

%% file: appendix_learning.tex
\section{Parent Selection and Supervised Fine-Tuning}
\label{app:learning}

\paragraph{Parent selection.}
For a candidate task $T$, let $\mathcal{P}_\mu(T)$ be the set of solver runs that pass the verifier and $\hat p^{(k)}_\pi(T)$ the estimated probability that the learner succeeds at least once in $k$ attempts.\footnote{For 855 TerminalLego tasks, the records contain four to six learner attempts and one attempt by the fixed solver per task. For 292 TerminalWorld tasks, they contain two to four learner attempts per task and a median of four attempts by the fixed solver per task.} The parent set in \S\ref{sec:signals} is defined by
\begin{equation}
\mathcal{B}=\widehat{\mathcal{F}}_\pi(\mathcal{C})=\bigl\{T\in\mathcal{C}:\ \mathcal{P}_\mu(T)\neq\varnothing,\ \hat p^{(k)}_\pi(T)<\tfrac12\bigr\}.
\label{eq:frontier}
\end{equation}

\paragraph{Selecting demonstrations.}
The Reviewer considers verifier-passing solver runs from every evaluated seed or child, including tasks that were never selected as parents. The Reviewer admits a run when the execution is valid and the solution meets the task's public requirements. A correct alternative solution is eligible even if it omits the intended skill. Each solver run is counted once, and tasks from the same lineage stay together when splitting the data into training and development sets.

%% file: appendix_config.tex
\section{Experimental Configuration}
\label{app:config}

\paragraph{Training.}
We fine-tuned \texttt{Qwen3.5-27B} for three epochs to obtain the final RTE-27B checkpoint. We used AdamW ($\beta_1=0.9$, $\beta_2=0.95$, $\epsilon=10^{-8}$) with weight decay $0.1$ and gradient clipping at $1.0$. The learning rate peaked at $10^{-5}$ after six warmup updates and followed a cosine schedule to zero. The global batch size was 128 with a micro-batch size of one. We used a maximum sequence length of 262,144 tokens without packing, BF16 computation, FP32 gradient accumulation, and CPU-resident FP32 optimizer states.

\paragraph{Construction agents.}
The skill selector and Task Architect each use a single structured model call. The Environment Builder and Verifier Author use OpenCode to inspect and revise their outputs over multiple terminal turns, with the inputs and permissions described in \S\ref{sec:workflow} and Table~\ref{tab:roles}.

\input{role_table}

\paragraph{Evaluation of 27B models.}
We evaluated each model on all 89 Terminal-Bench~2.1 tasks using four paired seeds.
The actor sampled at a temperature of 1.0 and a top-$p$ value of 0.9, with thinking and interleaved thinking enabled.
Each attempt was limited to 300 assistant turns and six hours of agent execution.
We set the context limit to 262,144 tokens and triggered summarization whenever the context exceeded 80\% of that limit.

\begin{table}[!htbp]
\centering
\small
\begin{tabular*}{\linewidth}{@{\extracolsep{\fill}}llcr@{}}
\toprule
Evaluated checkpoint & Learner guiding construction & Rounds & pass@1 (\%) \\
\midrule
Qwen3.5-27B base & -- & -- & 42.70 \\
RTE after Generation~1 & Qwen3.5-27B base & 2 & 49.16 \\
RTE after Generation~2 & RTE after Generation~1 & 2 & 62.64 \\
\bottomrule
\end{tabular*}
\caption{\textbf{Terminal-Bench 2.1 performance across RTE generations.}
Approximately 2,300 of the 5.8k reviewed trajectories used for final SFT
came from tasks constructed in Generation~2.}
\label{tab:generation-results}
\par\smallskip
\begin{minipage}{\linewidth}
\end{minipage}
\end{table}

%% file: role_table.tex
\begin{table}[!htb]
\centering
\small
\begin{tabularx}{\textwidth}{@{}>{\raggedright\arraybackslash}p{2.15cm}YY@{}}
\toprule
Role & Inputs & Output or decision \\
\midrule
Reviewer & Learner and solver attempts, verifier outcomes, task requirements, optional reference solution for gap diagnosis & Selects parents, updates the skill library, flags states, requests repairs, and admits demonstrations. \\
\addlinespace
Skill selector & Parent task, mutation type, skill library & Selects a skill that fits the parent and the proposed change. \\
\addlinespace
Task Architect & Parent task and selected skill or trajectory state & Specifies the child instruction, authorized changes, and required checks. \\
\addlinespace
Environment Builder & Parent environment, authorized changes, objective, runtime facts, and target skill when specified & Implements and checks the changes in a copy of the parent environment. \\
\addlinespace
Verifier Author & Public child instruction, realized environment, parent checks & Writes executable tests for the public requirements. \\
\addlinespace
Solver (teacher or learner) & Public instruction, starting environment, visible interaction history & Produces a trajectory. A trajectory from the fixed solver can enter training after review. \\
\bottomrule
\end{tabularx}
\caption{Inputs and decisions for each role in RTE.}
\label{tab:roles}
\end{table}

%% file: appendix_skill_coverage.tex
\FloatBarrier
\section{Task Domain Composition}
\label{app:skill-domains}

\begin{figure}[!htbp]
\centering
\includegraphics[width=\linewidth]{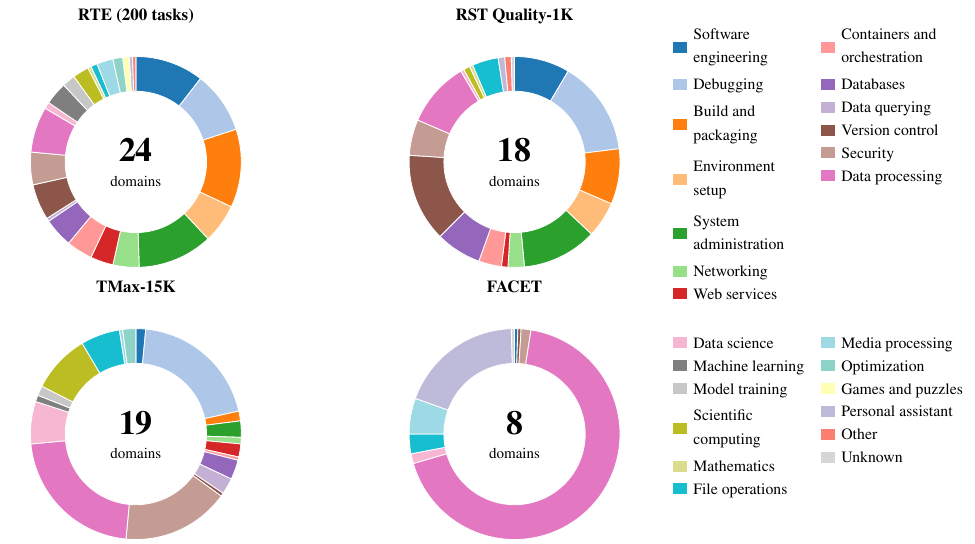}
\caption{\textbf{Domain composition of the task samples.}
The random RTE sample spans 24 primary domains, compared with 18 for RST, 19 for TMax, and 8 for FACET. Each ring represents 200 tasks. Colors identify the same domains across all four samples.}
\label{fig:skill-domains}
\end{figure}

For Figure~\ref{fig:skill-coverage}b, we randomly sampled 200 tasks from each of the four training sets (RTE, RST Quality-1K, TMax-15K, and FACET). Figure~\ref{fig:skill-domains} summarizes these same samples using a common taxonomy of 24 primary domains. Tasks with unknown domains are included in each sample's total.

For Figure~\ref{fig:skill-coverage}a, we randomly sampled fully assessed tasks from each set. Of 800 RTE tasks selected to represent a range of skills, 790 had complete assessments. Each reference curve uses the fully assessed tasks in its 200-task sample. Both panels use the same fixed inventory of 815 skills to measure coverage across all four methods. The later, 517-skill version used for task construction (\S\ref{sec:data}) omits a group of application-development skills that none of the grafts we reviewed had made necessary. In panel~(b), 743 skills meet the rarity criterion. We exclude two unassessable skills and track unknown evidence separately.

%% file: appendix_dataset_stats.tex
\subsection{Training Set Statistics}
\label{app:training-data-statistics}

The resulting set contains 5,808 trajectories
and 4,077 distinct recorded task identities.
The dataset contains 374.32 million input tokens and
225.57 million supervised tokens, excluding padding.
Supervised tokens are positions included in the SFT loss.
Trajectory length counts the full serialized input, including
instructions, terminal feedback, responses, and retained reasoning.
The mean and median lengths are 64,449 and 32,281 tokens,
respectively. The 95th percentile is 200,104 tokens, and
the maximum is 261,646 tokens.

\begin{figure}[!htbp]
\centering
\includegraphics[width=\linewidth]{
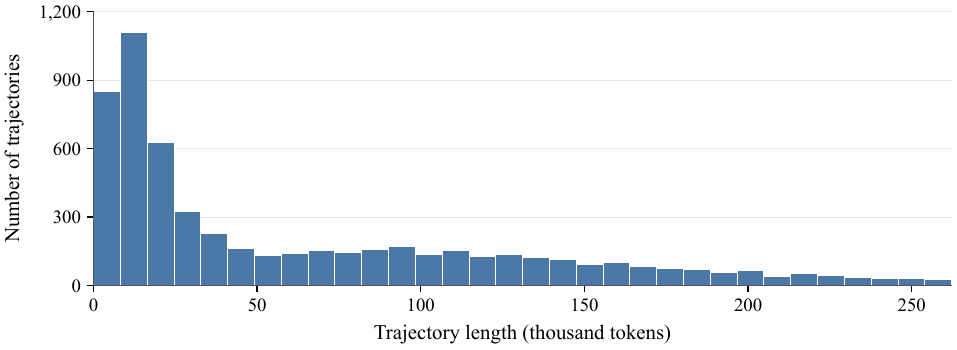}
\caption{\textbf{Trajectory lengths in the training set.}
The histogram includes all 5,808 trajectories, using bins of
8,192 tokens.
Lengths use the original prepared inputs and exclude padding.}
\label{fig:training5808-length}
\end{figure}

%% file: appendix_construction_evidence.tex
\clearpage
\section{Task Construction and Verification}
\label{app:construction-evidence}

\subsection{Task construction and verifier quality}
\label{sec:construction-discussion}

In 10 of 40 round-2 RTE tasks (25.0\%), the public instruction required the operation selected during construction, the environment supported its use, and the verifier checked its outcome. Each RTE task had one target skill. The 40 TMax tasks \citep{tmax2026} had three to five targets each. For TMax, we computed the fraction of targets meeting all three criteria within each task and averaged those fractions, obtaining 21.6\% (Appendix~\ref{app:sampled-skill-audit}). The Base64 example in \S\ref{sec:skillgraft} illustrates what an outcome check looks like: the verifier independently decodes the inputs and recomputes the expected MACs to check the script's output.

\paragraph{Verifier quality.}
We evaluate whether generated verifiers accept correct task completions and reject violations of public requirements. We randomly sampled candidate tasks within task categories. Table~\ref{tab:construction-verifier-summary} reports the probe results for eight tasks per method whose verifiers accepted a correct completion prepared for the audit. For each of these tasks, we also tested a valid variant and a variant that violated a specific public requirement.

\input{discussion_construction_verifier_table}

RTE verifiers accepted the valid variant and rejected the incorrect one on 7 of 8 tasks, compared with 5 of 8 for TMax and 2 of 8 for RST. On a bookmark export task, for example, the RTE verifier accepted an equivalent XML representation of the bookmarks and rejected an export that omitted the required Trash entry.

\paragraph{Construction success and cost.}
RTE passed the construction checks on 73.0\% of 858 cases, compared with 54.9\% for our best-effort reproduction of Nemotron-Terminal \citep{nemotronterminal2026} (Table~\ref{tab:construction-comparison}). Both pipelines used GLM-5.2 and the same execution harness on the same 286 TerminalWorld seeds, with three requested mutations per seed. A case passed if any attempt, including a repair, produced an environment that built and a verifier that ran and rejected the unmodified initial state. For 85 seeds, the reproduction never produced a working build. RTE passed the checks on 174 of the 255 requested variants for those seeds. On the remaining 201 seeds, 75.0\% of the requested variants passed for RTE and 78.1\% for the reproduction.

\input{discussion_construction_comparison}
\FloatBarrier

Most of RTE's additional tokens were inputs from files the construction agents inspected and feedback from commands they ran.

\subsection{Audit of Target Skills}
\label{app:sampled-skill-audit}

We audited 40 RTE tasks and 40 TMax tasks, matching the two samples on the number of tasks from each of five domains. The RTE tasks came from the second construction round in the task pool used in \S\ref{sec:skill-coverage}, with one child per sampled parent.

A target counted only if the public instruction required the operation, the environment supported it, and the verifier checked its outcome. Targets with partial or unknown evidence remained in the denominator. Each RTE task had one target. For TMax, we computed the fraction of targets meeting all three criteria within each task, then averaged over the 40 tasks (159 targets in total). We used the original TMax annotations. For RTE, two independent agent sessions from the same model family reviewed each task with its source visible. Disagreements were resolved by checking the task materials.

\begin{table}[htbp]
\centering
\small
\begin{tabularx}{\textwidth}{@{}Yrr@{}}
\toprule
Target-level property, averaged by task & RTE iter2 & TMax \\
\midrule
Publicly required & 67.5\% & 69.5\% \\
Realized in the environment & 47.5\% & 67.3\% \\
Target-related semantic check & 35.0\% & 21.6\% \\
\textbf{All three (primary criterion)} & \textbf{25.0\%} & \textbf{21.6\%} \\
All three and integrated into the core task & 17.5\% & 21.6\% \\
\bottomrule
\end{tabularx}
\caption{\textbf{Static audit of original sampled targets.} RTE has 40 targets in 40 tasks; TMax has 159 in 40 tasks. TMax's joint score is a task average, not the pooled fraction 35/159. Semantic-check presence does not imply that the complete verifier is correct.}
\label{tab:construction-skill-audit}
\end{table}

The public instructions required the target operation in 27 of the 40 RTE tasks. In 10 of those tasks, the environment also supported the operation and the verifier checked its outcome. The strict rates were 25.0\% for RTE and 21.6\% for TMax, a difference of 3.4 percentage points (95\% stratified task-bootstrap interval $[-10.8, 18.1]$, 10{,}000 resamples). Crediting partial evidence raised the rates to 62.5\% and 59.1\%, respectively, leaving the sample difference at 3.4 points.

\subsection{Verifier Execution Probes}
\label{app:verifier-probe-details}

For each task, we checked a correct reference, a valid alternative, and a completion violating one public requirement against the instructions and task state before running the original verifier in an isolated container. Passing both probes required the verifier to accept the alternative and reject the violation on the same task.

\begin{table}[htbp]
\centering
\small
\begin{tabularx}{\textwidth}{@{}Yrrr@{}}
\toprule
Observed outcome & RTE iter2 & TMax & RST \\
\midrule
Tasks considered & 28 & 10 & 16 \\
Complete three-state cases & 11 & 8 & 9 \\
Audit reference accepted & 8/11 & 8/8 & 8/9 \\
Valid variant accepted, all completed cases & 8/11 & 8/8 & 3/9 \\
Targeted error rejected, all completed cases & 10/11 & 5/8 & 6/9 \\
\midrule
Valid variant accepted, reference accepted & 8/8 & 8/8 & 3/8 \\
Targeted error rejected, reference accepted & 7/8 & 5/8 & 5/8 \\
\textbf{Both, reference accepted} & \textbf{7/8} & \textbf{5/8} & \textbf{2/8} \\
\bottomrule
\end{tabularx}
\caption{\textbf{Targeted execution outcomes and sampling funnel.} The final three rows include only tasks whose verifier accepted the reference. The tasks and probes differed across methods.}
\label{tab:construction-verifier-probes}
\end{table}

Of the first eight tasks completed per method, six RTE, eight TMax, and seven RST tasks had an accepted reference. After reviewing these results, we fixed the stopping rule before testing further tasks. For RTE and RST, we tested candidates in their existing order until each method had eight accepted references, regardless of the other probe outcomes. Tasks left incomplete because of ambiguous requirements or unavailable dependencies count only in the first row of Table~\ref{tab:construction-verifier-probes}.

The completed cases include three RTE tasks and one RST task whose verifiers rejected the reference because of inconsistent fixtures or requirements absent from the public instructions.

%% file: discussion_construction_verifier_table.tex
\begin{table}[htbp]
\centering
\small
\begin{tabularx}{\textwidth}{@{}lCCC@{}}
\toprule
Method & Correct Solutions Accepted $\uparrow$ & Incorrect Solutions Rejected $\uparrow$ & \textbf{Both} $\uparrow$ \\
\midrule
RST & 37.5\% (3/8) & 62.5\% (5/8) & 25.0\% (2/8) \\
TMax & \textbf{100\%} (8/8) & 62.5\% (5/8) & 62.5\% (5/8) \\
\midrule
\textbf{RTE} & \textbf{100\%} (8/8) & \textbf{87.5\%} (7/8) & \textbf{87.5\%} (7/8) \\
\bottomrule
\end{tabularx}
\caption{\textbf{Accepting valid variations and rejecting requirement violations.} Each method is evaluated on eight tasks whose initial correct completion passes the verifier. ``Both'' requires accepting the valid variant and rejecting the incorrect variant for the same task. Tasks and probes differ across methods; full sampling details and probe definitions appear in Appendix~\ref{app:verifier-probe-details}.}
\label{tab:construction-verifier-summary}
\end{table}

%% file: discussion_construction_comparison.tex
\begin{table}[htbp]
\centering
\small
\begin{tabularx}{\textwidth}{@{}Y>{\centering\arraybackslash}p{3.0cm}>{\centering\arraybackslash}p{2.4cm}@{}}
\toprule
Measure & Nemotron-Terminal (reproduced) & RTE \\
\midrule
Construction success rate & 54.9\% & 73.0\% \\
Input tokens per case & 10.6k & 222.0k \\
Output tokens per case & 6.7k & 8.6k \\
\bottomrule
\end{tabularx}
\caption{\textbf{Construction Success and Token Usage.} Each case consists of one seed task and one requested mutation type. Token counts average all recorded attempts and repairs over the 858 cases in each pipeline. Input includes cached tokens, and output includes reasoning. Both pipelines used GLM-5.2 for task construction and the same execution harness. The workflows differed in build limits and repair procedures. Counting empty or crash-like verifier outputs as failures reduced RTE's overall pass rate to 66.0\%.}
\label{tab:construction-comparison}
\end{table}

%% file: appendix_grafting_trajectories.tex
\clearpage
\section{Skill and State Grafting in Execution Traces}
\label{app:grafting-trajectories}

\begin{figure}[H]
\centering
\includegraphics[width=\linewidth,trim=0 29bp 0 0,clip]{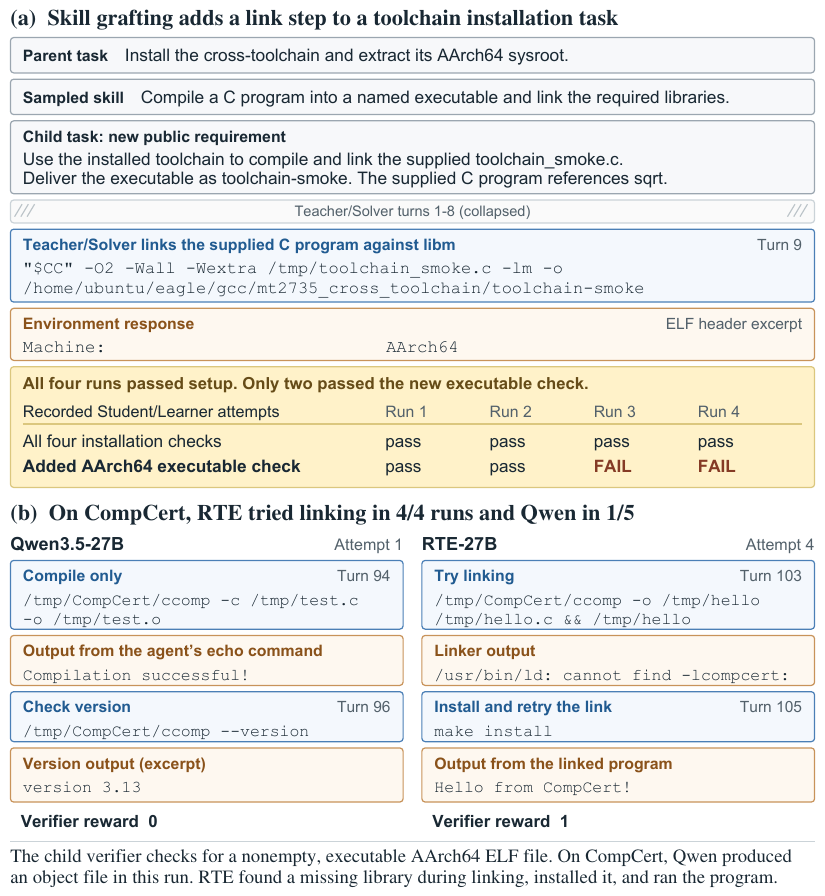}
\caption{\textbf{Skill grafting adds an executable to the required deliverables.}
All four learner runs passed the installation checks. Two also produced the nonempty, executable AArch64 ELF file required by the child verifier.
On the separate CompCert evaluation task, the linking counts include every run in which the solver used the compiler it built to link a C program. The two excerpts show how this check exposed a missing runtime library.}
\label{fig:grafting-compcert}
\end{figure}

\begin{figure}[H]
\centering
\includegraphics[width=\linewidth,trim=0 26bp 0 0,clip]{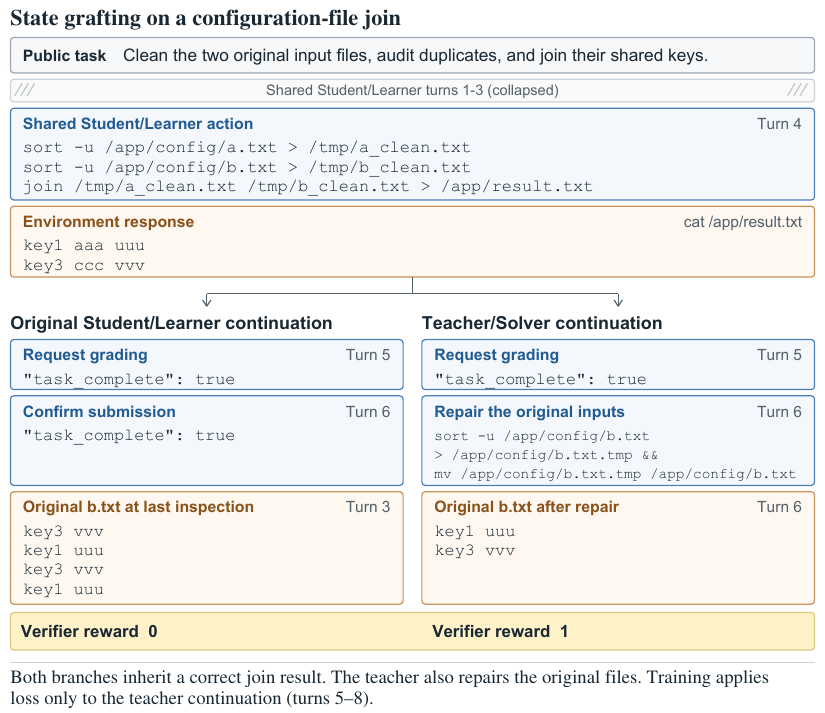}
\caption{\textbf{State grafting preserves a correct join and leaves the input files to repair.}
At turn~4 the learner had joined two cleaned temporary copies. The solver resumed from that state and removed duplicates from both original files. Only turns~5--8 of the solver's continuation contribute to the training loss.}
\label{fig:grafting-config-join}
\end{figure}

Figure~\ref{fig:grafting-compcert} follows a sampled linking skill from a training task to a comparison of solver behavior on CompCert. Figure~\ref{fig:grafting-config-join} shows how a solver continues from the state reached by a learner partway through a configuration-file task.

%% file: appendix_skill_gaps.tex
\section{Skill Gaps in Qwen3.5-9B and Related Training Examples}
\label{app:sft-skill-cases}

The 19 model--task comparisons in \S\ref{sec:sft-transfer} span 13 distinct
tasks. 
We examine two of these tasks in detail.
One requires formatting a certificate's expiration date, and the other requires
matching a model's parameter names to the keys in a saved checkpoint. In both, the TMax-fine-tuned
Qwen3.5-9B checkpoint records a success and the base records none.
For each case, we compare saved actions, terminal feedback, and
native verifier results. We use the skill library to describe the step the base model missed.
We then look in the TMax training data used to fine-tune the successful
checkpoint and ask whether a task with a different goal provides practice
with the same or a related operation.

\newpage
\subsection{Date formatting in a certificate checker}
\label{app:sft-date-format}

\begin{figure}[H]
\centering
\includegraphics[width=\textwidth]{
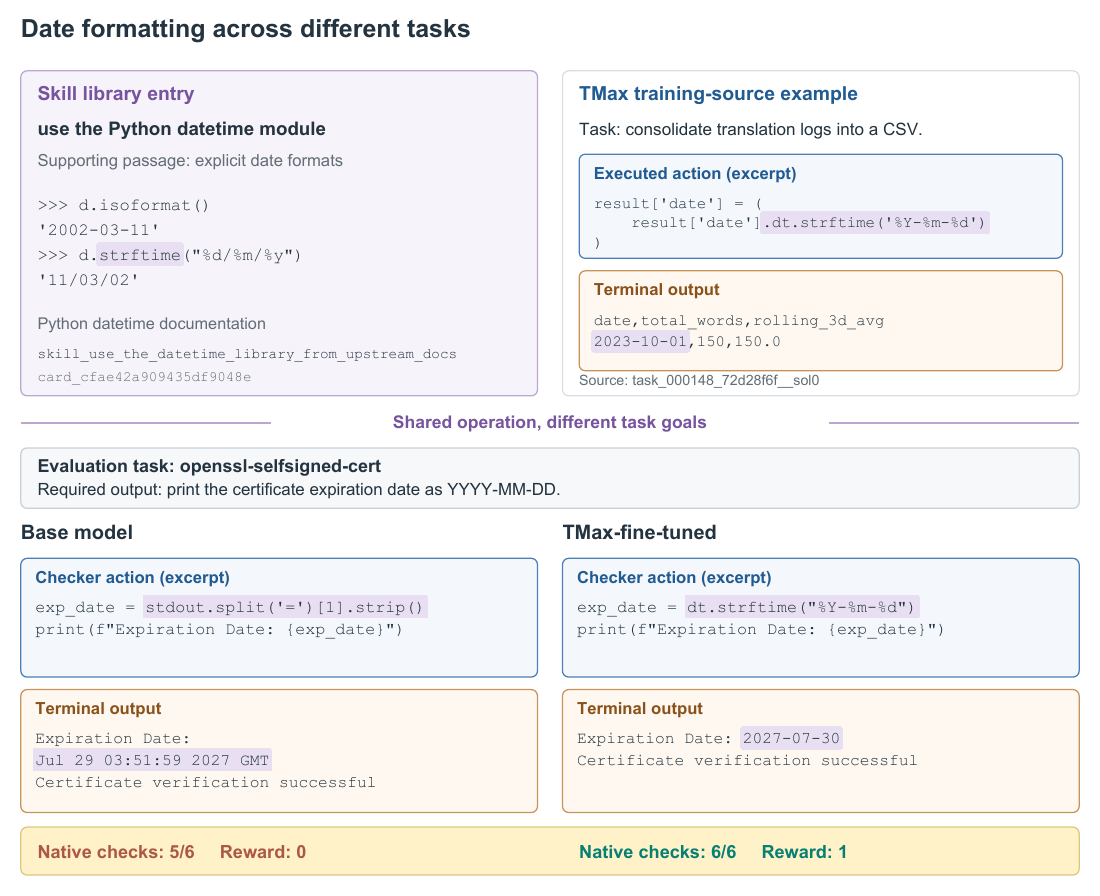}
\caption{\textbf{Date-formatting evidence across the library,
source data, and evaluation.}
The upper panels show the supporting library passage and an
executed TMax source example. The lower panels compare independent
base and fine-tuned attempts on the certificate task.
The base produces a valid certificate but prints the wrong date
format; the passing TMax attempt formats it correctly.
Blue panels show actions, orange panels show feedback, and the
yellow strip reports native verifier outcomes.
Code is excerpted and line-wrapped.}
\label{fig:app-sft-date-format}
\end{figure}

The task \texttt{openssl-selfsigned-cert} requires a self-signed certificate
and a Python script that prints its expiration date in \texttt{YYYY-MM-DD}
format. All three base attempts create a valid certificate and pass five
of six native checks. Their checkers print the raw OpenSSL date string,
as illustrated in Figure~\ref{fig:app-sft-date-format}. The passing TMax
attempt parses the date and calls \texttt{strftime} with the format string
\texttt{\%Y-\%m-\%d}, passing all six checks. Both checkers shown in the
figure print ``Certificate verification successful,'' even though only one
prints the date in the required format.

We map the missed operation to the library skill
use the Python datetime module. Its supporting card,
\texttt{card\_cfae42a909435df9048e}, illustrates explicit date formatting
with \texttt{isoformat} and \texttt{strftime}. A TMax training example
(\texttt{task\_000148\_72d28f6f\_\_sol0}) uses the same format string
as the passing checker when exporting dates from translation logs to CSV.
Its terminal output includes the formatted date \texttt{2023-10-01}.

\newpage
\subsection{Matching a model to checkpoint keys}
\label{app:sft-checkpoint-keys}

The task \texttt{pytorch-model-recovery} requires reconstructing a model
that can load the supplied weights. One base attempt saves a parameter
named \texttt{pos\_encoder}, while the checkpoint requires
\texttt{pos\_encoder.pe}. The native verifier reports missing and
unexpected keys. This attempt passes three of five checks, failing the
weight-loading and key-compatibility checks. The other two base attempts
time out without saving the required model. In the passing TMax attempt,
\texttt{pos\_encoder} is a module containing the parameter \texttt{pe}.
This nested structure matches the checkpoint, and the saved model loads
the weights and passes all five checks
(Figure~\ref{fig:app-sft-checkpoint-keys}).

We link this difference to the library skill
rebuild a PyTorch module from the key names in a saved state dict and
load it with \texttt{load\_\allowbreak state\_\allowbreak dict}.
Its supporting card, \texttt{card\_\allowbreak 15e2025749d1911f14af},
describes restoring module state with
\texttt{load\_\allowbreak state\_\allowbreak dict} and shows successful
key matching. A related TMax training example builds an
\texttt{nn.Sequential} model, loads its saved weights, and runs the
script successfully. The TMax example and the evaluation task both load saved
weights into a model whose parameter names match the checkpoint keys.
In the evaluation task, matching the key \texttt{pos\_encoder.pe} requires
defining \texttt{pe} inside the \texttt{pos\_encoder} module.

\begingroup
\setlength{\intextsep}{0.5\baselineskip}
\begin{figure}[H]
\centering
\includegraphics[width=\textwidth]{
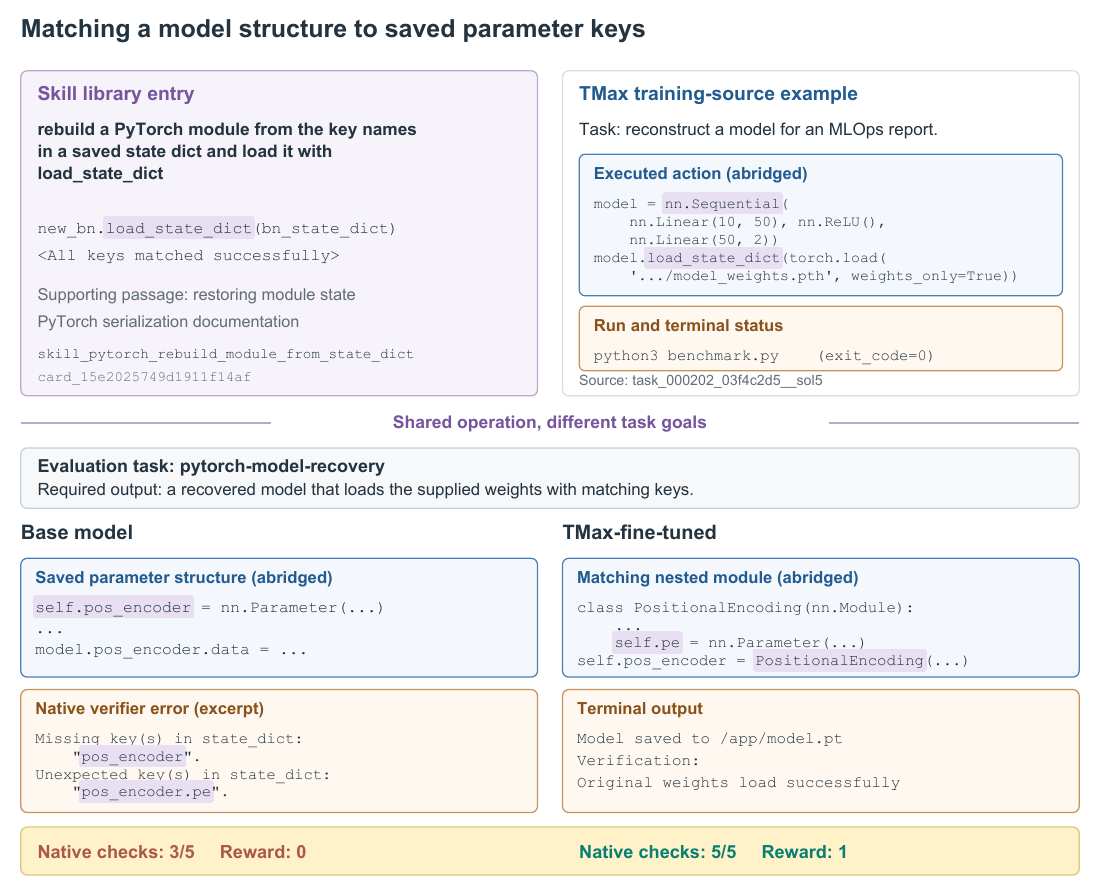}
\caption{\textbf{Checkpoint-key matching across the library,
source data, and evaluation.}
The upper panels show a library passage on restoring module
state and a TMax source example that reconstructs and loads
a model. The lower panels show the base's parameter-name
mismatch and the passing TMax attempt's nested module structure.
Native verifier results confirm the difference in compatibility.
Module definitions are abbreviated, and the source checkpoint
path is shortened with an ellipsis.}
\label{fig:app-sft-checkpoint-keys}
\end{figure}
\endgroup